\documentclass[10pt,twocolumn,letterpaper]{article}

\usepackage[pagenumbers]{cvpr} 

\usepackage{microtype}
\usepackage{nicematrix}
\usepackage{array,multirow,tabularx,colortbl}
\definecolor{JERAGroupGray}{HTML}{E1E1E1}
\definecolor{JERARefGray}{HTML}{F1F1F1}
\definecolor{JERALightBlue}{HTML}{DCEBFA}

\definecolor{cvprblue}{rgb}{0.21,0.49,0.74}
\usepackage[pagebackref,breaklinks,colorlinks,allcolors=cvprblue]{hyperref}

\def\confName{CVPR}
\def\confYear{2027}

\title{JERA: Judgment-Guided Evidence Routing and Arbitration for Streaming Video Understanding}

\author{
Yansong Bai\thanks{Equal contribution.}, 
~Sitong Gong\footnotemark[1], 
~Lu Zhang, 
~Yingli Hou,
~Huchuan Lu,
~Yunzhi Zhuge\ \ \thanks{Corresponding author: zgyz@dlut.edu.cn} \\
IIAU Lab, Dalian University of Technology
}
\begin{document}
\maketitle
\begin{abstract}
We propose \textbf{JERA}, a training-free framework for judgment-guided
evidence routing and arbitration in streaming video understanding.
Streaming reasoning requires evidence across temporal contexts, yet relevant
observations can remain incomplete, accumulated history can introduce
interference, and current and historical evidence can support conflicting answers.
JERA coordinates relevance, sufficiency, and answer-support judgments to
control evidence acquisition, retention, and prediction selection.
Specifically, (i) Event-aware Relevance Gating organizes observations
into event-level memories and routes inference toward current evidence,
historical evidence, or cross-source arbitration according to query relevance.
(ii) Progressive Evidence Refinement retrieves history when evidence
is insufficient and retains the highest-sufficiency evidence combination, decoupling
historical exploration from evidence use.
(iii) Conflicting Evidence Arbitration independently generates current
and historical candidates when source selection is ambiguous, resolving
disagreements through joint sufficiency and candidate-specific answer-support assessment.
JERA improves OVO-Bench overall and Backward Tracing accuracy by 5.01 and
10.57 percentage points over SimpleStream with the same backbone, and
achieves 83.72\% accuracy on StreamingBench's RTVU subset.
These results demonstrate stronger historical reasoning with competitive
real-time perception through coordinated evidence judgments.

\end{abstract}
\begin{figure}[!htbp]
  \centering
  \includegraphics[width=\columnwidth]{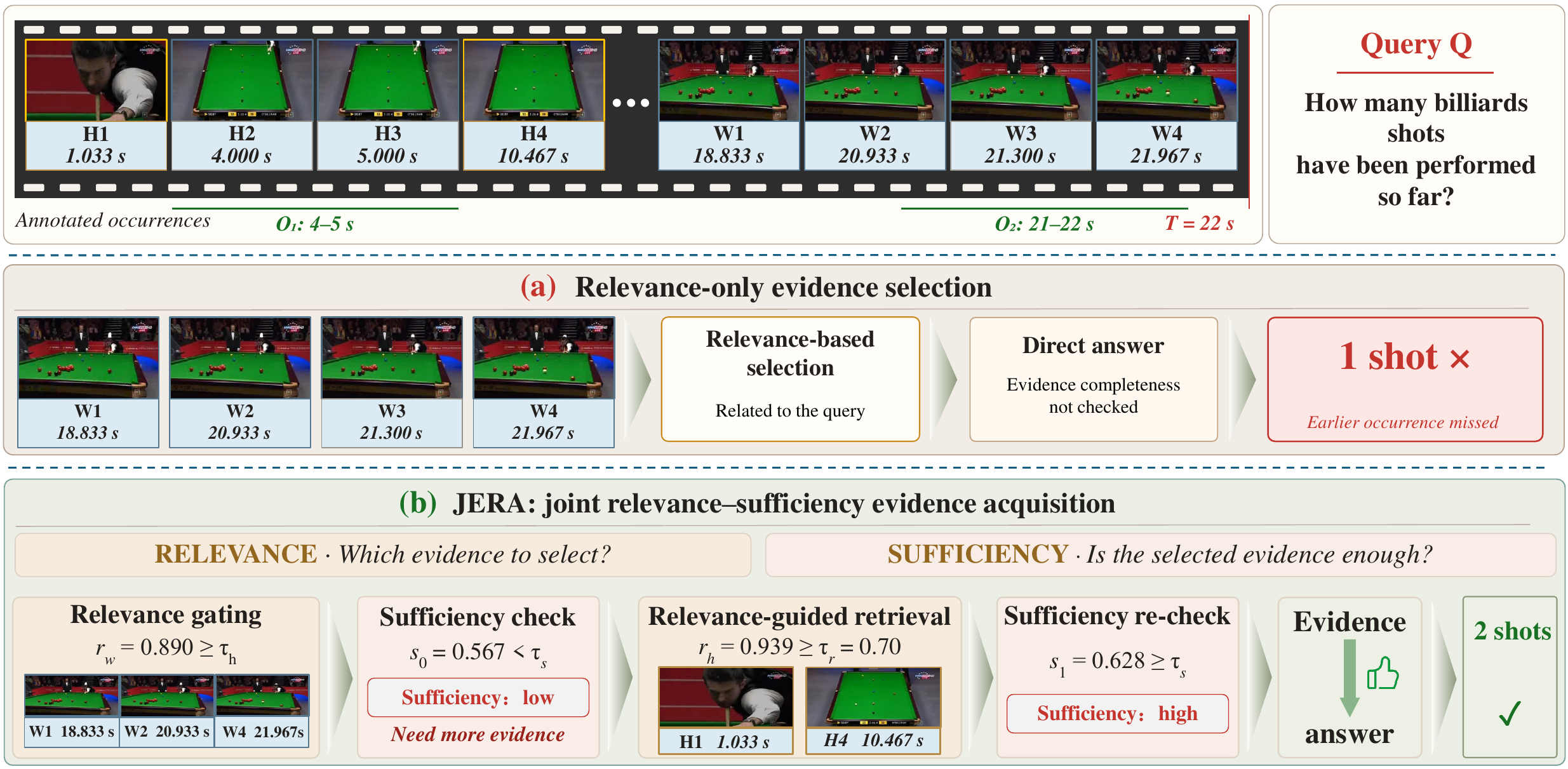}
  \caption{\textbf{Motivation for JERA}.
(a) Relevance does not guarantee sufficiency: query-relevant observations
omit an earlier billiards shot, yielding an incorrect count.
(b) JERA therefore jointly assesses relevance and sufficiency, retrieves
historical observations, and reassesses the expanded evidence to recover
the missed occurrence and obtain the correct count.
}
  
  \label{fig:teaser}
\end{figure}    
\section{Introduction}

Streaming video understanding aims to enable multimodal large language models (MLLMs) to continuously perceive evolving visual streams and respond to queries based on observations available at the time of questioning~\cite{chen2024videollm,niu2025ovo,lin2026streamingbench}. Unlike offline video understanding, streaming scenarios require models to handle diverse temporal evidence demands, ranging from recognizing current states and recalling past events to reasoning about relationships across multiple events~\cite{niu2025ovo,huang2025online}. However, relevant visual evidence may be sparsely distributed across time, while object states and ongoing activities continuously evolve. Under limited context and computational budgets, the key challenge is therefore not merely to retrieve query-related observations, but also to determine whether the selected evidence provides sufficient information to answer the query.


Existing approaches to streaming video understanding manage visual evidence through recent-frame observation~\cite{shen2026simple}, memory compression~\cite{zhang2025flash,zeng2026streamforest,zhang2026hermes}, and query-guided historical retrieval~\cite{di2025streaming,liang2026oasis}, supporting access to current and past observations. To accommodate varying query demands, recent studies have explored adaptive evidence acquisition, using query requirements, evidence sufficiency, and uncertainty signals to determine whether and which additional visual observations to acquire~\cite{xu2026spare,zhang2026streamscout,hu2026supervising}.


Despite these advances, acquiring relevant observations does not establish a reliable basis for streaming inference. Temporal misalignment can direct reasoning toward the wrong evidence: semantically related observations may describe outdated states or omit earlier events required by the query. Selecting an appropriate temporal source still leaves the problem of incomplete evidence Fig.~\ref{fig:teaser}(a). Historical retrieval can recover missing information, yet accumulating additional observations can introduce redundancy and interference that undermine the reasoning context~\cite{xu2026spare,shen2026simple}. The difficulty becomes more acute when current and historical observations support incompatible predictions: both sources can be relevant, while relevance alone cannot establish which answer is better supported. These failures expose an unresolved gap between accessing useful observations and determining how they should inform the final answer.

Our central insight is to coordinate three complementary judgments during inference: \emph{query relevance}, \emph{evidence sufficiency}, and \emph{candidate-specific answer support}. Relevance identifies query-aligned observations, sufficiency assesses whether they contain enough information to answer, and answer support evaluates whether a prediction is justified by the evidence. Their roles are distinct: relevant observations can remain incomplete, while sufficient evidence does not guarantee a supported prediction. Coordinating these judgments provides a unified basis for controlling the evidence retained for reasoning and selecting the answer Fig.~\ref{fig:teaser}(b).


We propose \textbf{JERA} (\textbf{J}udgment-Guided \textbf{E}vidence \textbf{R}outing and \textbf{A}rbitration), a training-free framework that coordinates evidence acquisition, retention, and answer selection. Event-aware Relevance Gating (ERG) organizes the stream into event-level memories and routes inference toward current evidence, historical evidence, or cross-source arbitration through query-conditioned relevance judgments. For a prioritized source, Progressive Evidence Refinement (PER) retrieves history when evidence is insufficient and retains the highest-sufficiency evidence combination for final reasoning. This decouples historical exploration from final evidence use, recovering missing information without committing to every accumulated observation. When source selection is ambiguous, Conflicting Evidence Arbitration (CEA) independently generates current and historical candidates, preserving their associations with supporting observations, and resolves disagreements through joint assessment of evidence sufficiency and candidate-specific answer support. We instantiate these judgments with the pretrained multimodal decision model JEV~\cite{autotrust_jev9b_2026}, without task-specific fine-tuning. JERA thus explicitly controls which temporal evidence to acquire, which evidence state to retain, and which prediction to accept. \looseness=-1

Our main contributions are summarized as follows:
\begin{itemize}
    \item We introduce JERA, a framework that coordinates relevance, sufficiency, and comparative judgments to control evidence acquisition and reasoning for streaming video understanding.
    \item We develop ERG for query-dependent routing, PER for
    sufficiency-guided refinement, and CEA to arbitrate independently generated current and historical answers using evidence sufficiency and candidate-specific answer support.
    \item Experiments on OVO-Bench and StreamingBench
    demonstrate improved performance and reliable
    conflict resolution. Controlled ablations and evidence-level analyses characterize the contribution of each mechanism.
\end{itemize}

\section{Related Work}

\subsection{Streaming Video Understanding}
\label{sec:rw_streaming_video}
Streaming video understanding requires models to answer temporally situated queries using only the observed video prefix~\cite{lin2026streamingbench,niu2025ovo}. Memory-based approaches preserve historical observations through compact memory representations, hierarchical organization, or video KV-cache retrieval~\cite{di2025streaming,huang2025online,zhang2025flash,zeng2026streamforest,zhang2026hermes}. However, the utility of history depends on the query: SimpleStream highlights a trade-off between historical recall and current-scene perception~\cite{shen2026simple}. Because neither source is uniformly preferable across
queries, subsequent methods adapt evidence access to
the temporal demands of each question. SPARE uses a sufficiency gate to supplement recent observations with historical clips~\cite{xu2026spare}, while StreamScout learns when to acquire broader or query-salient views~\cite{zhang2026streamscout}. ViSS/TVS further decouples view acquisition from answer
commitment, using confidence margins and cross-view
disagreement to guide additional observations and
prediction updates~\cite{hu2026supervising}. 
Together, these methods highlight the importance of
query-adaptive evidence access and motivate a broader
consideration of how evidence relevance, the sufficiency
of accumulated evidence, and support for competing
answers can be jointly assessed to guide evidence
refinement and final answer selection in streaming
video understanding under diverse temporal requirements.

\subsection{Evidence-driven Visual Reasoning}
\label{sec:rw_evidence_reasoning}
Evidence-guided visual reasoning couples inference with the acquisition and assessment of supporting observations. VideoAgent, VideoTree, and Deep Video Discovery explore query-relevant content through iterative tool use or hierarchical representations~\cite{wang2024videoagent,wang2025videotree,zhang2026deep}, while FreeRet combines multimodal retrieval with model-based reranking~\cite{zhu2025freeret}. Video-o3 incorporates iterative clue seeking and sufficiency-based termination~\cite{zeng2026video}; Open-o3-Video-v2 grounds actively acquired evidence in timestamps and object locations~\cite{meng2026open}. PACE further uses candidate-dependent contrastive cues to retrieve evidence that distinguishes plausible answers~\cite{xu2026finding}. Complementary to evidence acquisition, Jev introduces typed probabilistic decisions for controlling downstream workflows. Visual Jev shares visual context across independent questions~\cite{yu2026visual}, and PixelJev expresses image recognition and visual question answering as decisions over runtime candidates~\cite{zhou2026text}. VideoJev extends this paradigm to temporal grounding and video question answering through shared candidate scoring and reusable visual computation~\cite{zhu2026videojev}, while JEV-9B\cite{autotrust_jev9b_2026} supports visual decisions and generation within a shared backbone. Building on these capabilities, JERA coordinates relevance-based routing, sufficiency-controlled refinement, and conflict arbitration over streaming observations. Its arbitration explicitly compares current and historical
hypotheses under the query's temporal scope and intent.
\section{Method}
\label{sec:method}


\subsection{Overview}
\label{sec:overview}

\begin{figure*}[t]
  \centering
  \includegraphics[width=1\textwidth]{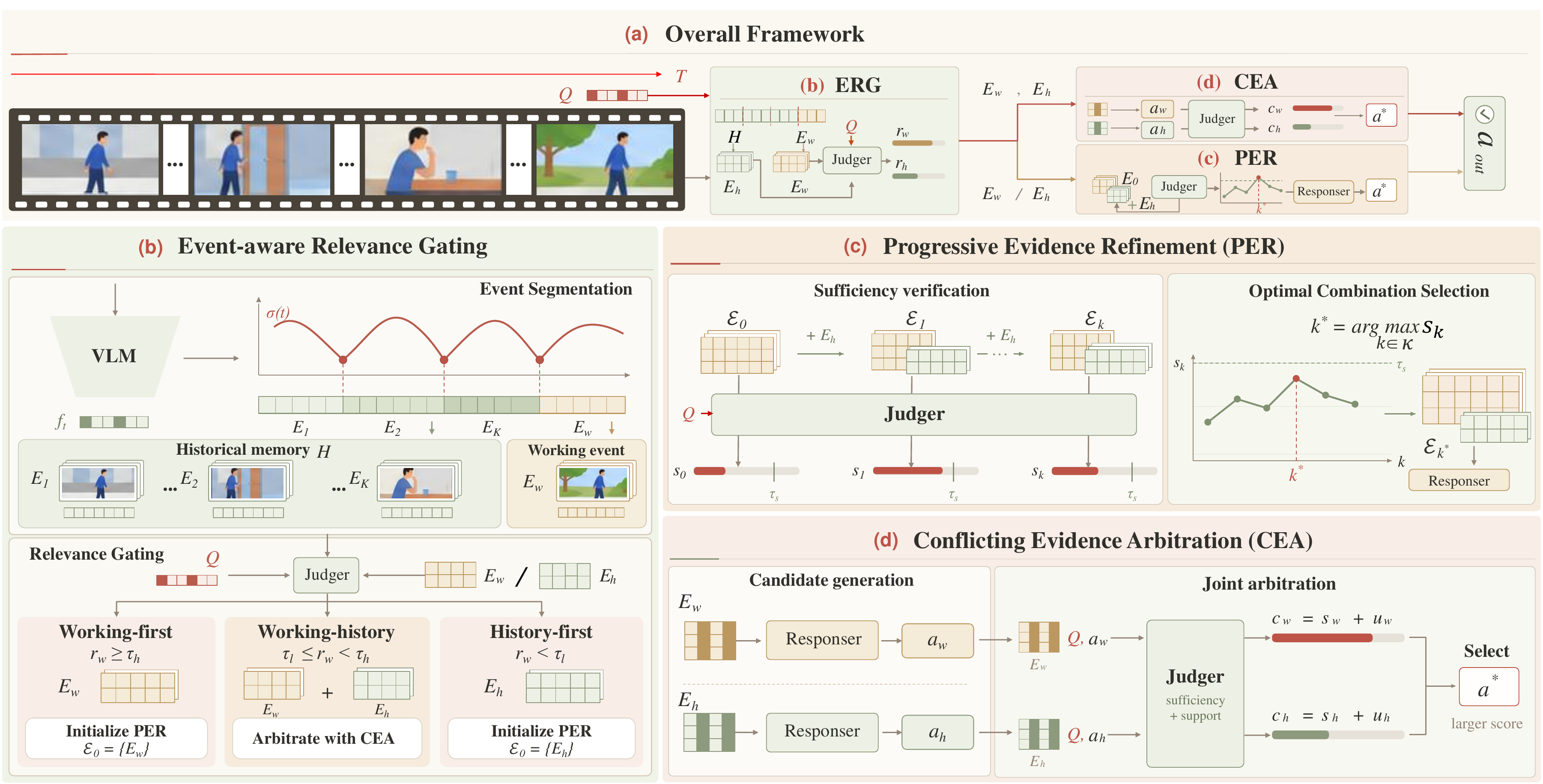}
  \caption{\textbf{Overall framework of JERA. }
  \textbf{(a)} JERA answers a query at time $T$ using only the observed video prefix. A shared backbone supports evidence judgment (Judger) and answer generation (Responser).
\textbf{(b) ERG} organizes the prefix into a working event and historical memory.
Relevance judgments route working or historical evidence to PER, or both sources to CEA.
\textbf{(c) PER} retrieves additional historical events when the selected evidence is insufficient. It retains the highest-sufficiency combination to limit interference from accumulated context.
\textbf{(d) CEA} independently generates candidate answers from working and historical evidence.It resolves disagreements by jointly assessing evidence sufficiency and candidate-specific answer support with respect to the query's temporal scope and intent. 
}
\label{fig:overview}
\end{figure*}

Given a query $Q$ at time $T$ and the observed video prefix $V_{\leq T}$,
JERA produces an answer using observations available up to $T$.
We organize this prefix into temporally ordered events, distinguishing the
latest working event $E_w$ from the historical memory
$\mathcal{H}=\{E_1,\ldots,E_K\}$.
Each event retains its temporal interval and visual observations, so that
subsequent judgments can account for both content and temporal context when assessing evidence for answer generation.

JERA adopts the pretrained JEV model~\cite{autotrust_jev9b_2026} without
task-specific fine-tuning. Its two modes share a multimodal backbone:
the Judger enables the decision adapter to assess evidence, while the Responser disables
it to generate answers. We denote Judger's decision probabilities by
$P_{\mathrm{J}}$.
As shown in Fig.~\ref{fig:overview}, \emph{Event-aware Relevance Gating}
(ERG, Sec.~\ref{sec:event_routing}) selects the initial evidence path.
\emph{Progressive Evidence Refinement}
(PER, Sec.~\ref{sec:evidence_reasoning}) acquires additional history when
that evidence is insufficient, whereas \emph{Conflicting Evidence Arbitration}
(CEA, Sec.~\ref{sec:conflict_arbitration}) compares answers generated
separately from working and historical evidence.

\subsection{Event-aware Relevance Gating}
\label{sec:event_routing}

The temporal scope of evidence varies across streaming queries: relevant
observations may come from the current event, historical events, or both.
Accordingly, Event-aware Relevance Gating organizes the observed video stream into events and adopts query-conditioned relevance judgments to determine which evidence sources to prioritize.


\noindent\textbf{Event Segmentation.}
To adaptively organize the video stream into events, we extract frame-level visual representations using the visual encoder of a pretrained vision-language
model (VLM) to identify semantic transitions within
the observed prefix. We identify event boundaries at local minima of the similarity between neighboring frame representations, subject to a minimum event duration.
The latest event is maintained as the working event $E_w$ with denser visual observations, while preceding events $\{E_{h}\}^{K}_{h=1}$ are stored in historical memory $\mathcal{H}$ as compact sets of query-independent representative frames.
This organization preserves recent visual detail and provides event-level units for subsequent relevance assessment and historical retrieval.

\noindent\textbf{Query-conditioned Gating.}
When a query $Q$ arrives, the Judger assesses which events in the memory are relevant to the query.
Specifically, for an event $E$, we construct a visual preview $\mathcal{P}(E)$ using representative frames and their temporal information, and provide it to the Judger together with $Q$.
The resulting relevance score is calculated as follows: 
\begin{equation}
    r(E,Q)=P_{\mathrm{J}}\!\left(
        \mathrm{relevant}=1\mid Q,\mathcal{P}(E)
    \right),
    \label{eq:event_relevance}
\end{equation}
where $r(E,Q)\in[0,1]$ measures the relevance of event $E$ to query $Q$, and $P_{\mathrm{J}}$ denotes the conditional decision distribution predicted by the Judger. The positive outcome $\mathrm{relevant}=1$ indicates that $E$ contains evidence useful for answering $Q$.
Next, we consider the working event $E_w$, which captures the visual context closest to the query time, as the initial evidence candidate and compute its relevance score $r_w=r(E_w,Q)$.
Based on $r_w$, we introduce a routing mechanism combining two thresholds $\tau_l<\tau_h$ to determine whether to initialize PER with current or historical evidence, or invoke CEA to arbitrate between the two sources:
\begin{equation}
    \operatorname{Route}(r_w)=
    \begin{cases}
        \mathrm{PER}(E_w), & r_w\geq\tau_h,\\
        \mathrm{CEA}(E_w,E_h), & \tau_l\leq r_w<\tau_h,\\
        \mathrm{PER}(E_h), & r_w<\tau_l,
    \end{cases}
    \label{eq:relevance_routing}
\end{equation}
where $E_h\in\mathcal{H}$ represents the historical event with the highest query relevance, and $\mathrm{PER}(E)$ denotes refinement initialized with evidence from $E$.
High or low working-event relevance directs PER to current or historical evidence, respectively, for sufficiency assessment and further retrieval when needed.
At intermediate relevance, CEA resolves disagreements between independently generated answers using evidence sufficiency and answer support.
Relevance thus guides initial evidence selection without solely determining evidence adequacy or the final answer.

\subsection{Progressive Evidence Refinement}
\label{sec:evidence_reasoning}


While ERG identifies initial evidence according to query relevance, these observations may still be insufficient to answer the query. Progressive Evidence Refinement therefore alternates sufficiency assessment by retrieving historical events, retaining the evidence combination with the highest sufficiency score for answer generation.


\par\noindent\textbf{Sufficiency-Guided Retrieval. }
Starting from the evidence $\mathcal{E}_0$ determined by ERG, PER maintains an accumulated evidence state $\mathcal{E}_k$ at iteration $k$, comprising the selected frames and their temporal information.
The Judger assesses this evidence sufficiency together with $Q$:
\begin{equation}
    s_k=P_{\mathrm{J}}\!\left(
        \mathrm{sufficient}=1\mid Q,\mathcal{E}_k
    \right),
    \label{eq:evidence_sufficiency}
\end{equation}
where $s_k\in[0,1]$ is the sufficiency score, and $\mathrm{sufficient}=1$ indicates that the evidence as a whole provides enough information to answer $Q$.
If $s_k\geq\tau_s$, where $\tau_s$ is the sufficiency threshold, retrieval stops.
Otherwise, PER selects the highest-ranked unused historical event satisfying $r(E,Q)\geq\tau_r$, where $\tau_r$ is the minimum relevance threshold for additional evidence.
Its representative frames and temporal information are concatenated to $\mathcal{E}_k$ to form $\mathcal{E}_{k+1}$, which is then reassessed by the same Judger. Retrieval also stops when the historical-event budget is exhausted or no eligible event remains. One of the evaluated combinations is then selected.



\par\noindent\textbf{Optimal Combination Selection.}
Although historical evidence can provide missing information, additional observations may also introduce distractions and lower the predicted sufficiency.
If retrieval stops at the first combination with $s_k \geq \tau_s$, that combination has the highest score because all earlier scores are below $\tau_s$. If the budget is exhausted or no eligible event remains before the threshold is reached, an earlier combination may score higher than the final one.
PER therefore retains the highest-scoring combination across evaluated iterations and passes it to the Responser:
\begin{align}
    k^\star&=\operatorname*{arg\,max}_{k\in\mathcal{K}}s_k,
    \label{eq:best_evidence}\\
    \hat{a}&=\operatorname{Responser}\!\left(
        Q,\mathcal{E}_{k^\star}
    \right),
    \label{eq:evidence_answer}
\end{align}
where $\mathcal{K}$ denotes the set of evaluated iterations, $k^\star$ the selected iteration, and $\hat{a}$ the answer generated by the Responser.
Each evaluated combination contains the initial evidence
$\mathcal{E}_0$ and all historical events retrieved up to that
iteration. The maximization therefore ranges over the cumulative
combinations evaluated during retrieval.
Ties favor the earliest combination, avoiding additional context when the assessed sufficiency is unchanged.
When the final accumulated state scores lower than an earlier combination, the Responser uses the highest-scoring combination and excludes subsequent additions.
This separates the exploration of historical evidence from its final use, allowing further retrieval without committing the Responser to all accumulated observations.

\subsection{Conflicting Evidence Arbitration}
\label{sec:conflict_arbitration}

When the working event exhibits intermediate relevance, relevance alone does not clearly indicate whether current or historical evidence better supports an answer to the query.
We therefore introduce Conflicting Evidence Arbitration, which compares answers independently generated from the two sources as competing candidates.
The shared Judger resolves their disagreements by jointly assessing evidence sufficiency and support for each candidate answer.

\par\noindent\textbf{Candidate Generation.}
Given the working event $E_w$ and the most relevant historical event $E_h$ selected by the ERG, the shared Responser independently generates a candidate answer $a_i$ from each evidence source:
\begin{equation}
    a_i=\operatorname{Responser}(Q,\mathcal{E}_i),
    \quad i\in\{w,h\}.
    \label{eq:cea_candidates}
\end{equation}
The two candidates are generated separately, avoiding mixing potentially conflicting current and historical observations and preserving the association between each candidate and its supporting evidence.
If $a_w=a_h$, CEA returns the shared answer without further arbitration.
Otherwise, the Judger assesses evidence sufficiency and answer support for each candidate, and CEA selects the answer with the higher combined score as the final response to the query $Q$.


\par\noindent\textbf{Evidence-based Arbitration.}
When the candidates disagree, the shared Judger assesses both whether each source contains sufficient information and whether it supports the answer generated from it:
\begin{align}
    s_i&=P_{\mathrm{J}}\!\left(
        \mathrm{sufficient}=1\mid Q,E_i
    \right),
    \label{eq:cea_sufficiency}\\
    u_i&=P_{\mathrm{J}}\!\left(
        \mathrm{supported}=1\mid Q,a_i,E_i
    \right),
    \label{eq:cea_support}
\end{align}
where $s_i\in[0,1]$ measures whether $E_i$ provides enough information to answer $Q$.
The answer-support score $u_i\in[0,1]$ is the probability of the positive outcome $\mathrm{supported}=1$, indicating that $E_i$ supports $a_i$ as an answer to $Q$.
The first judgment concerns the evidence as a whole, while the second is conditioned on the specific candidate answer.
Both account for the query's temporal requirements through the temporal information in the evidence.

To incorporate both assessments, CEA assigns each candidate an arbitration score $c_i$ by combining the two judgments with equal weight:
\begin{equation}
    c_i=s_i+u_i,\qquad i\in\{w,h\}.
    \label{eq:cea_score}
\end{equation}
For conflicting candidates, the final answer $\hat{a}$ is selected as
\begin{equation}
    \hat{a}=
    \begin{cases}
        a_w, & c_w\geq c_h,\\
        a_h, & c_w<c_h.
    \end{cases}
    \label{eq:cea_selection}
\end{equation}
Ties favor the working-event candidate. This arbitration bases answer selection on both evidence sufficiency and support for the corresponding prediction.

\section{Experiment}

\subsection{Experimental Setup}
\label{sec:experimental setup}

\noindent\textbf{Benchmarks. }
We evaluate JERA on two streaming video understanding benchmarks:
OVO-Bench~\cite{niu2025ovo} and
StreamingBench~\cite{lin2026streamingbench}.
OVO-Bench covers three complementary temporal scenarios:
Real-Time Visual Perception, Backward Tracing, and Forward Active
Responding. Following the official evaluation protocol, we report
the average accuracy within each category and the macro-average
across the three categories.
For StreamingBench, we evaluate on the official Real-Time Visual
Understanding (RTVU) subset, comprising 2,500 questions across ten
task types, with overall accuracy serving as the evaluation metric.

\noindent\textbf{Implementation Details. }
JERA uses a shared Qwen3.5-9B backbone, with the JEV decision adapter
enabled for evidence judgment (Judger) and disabled for answer
generation (Responser).
For event segmentation, we use the pretrained SigLIP~\cite{zhai2023sigmoid} image encoder to extract frame-level visual representations. We retain denser visual evidence for the working event and a compact set of representative frames for each historical event.
On OVO-Bench, videos are sampled at 1\,FPS, with up to six frames
from the working event and three frames per retrieved historical
event. The historical relevance and evidence sufficiency thresholds are set to
$0.70$ and $0.60$, respectively, and historical retrieval is limited to at most six rounds for each query.

For StreamingBench, each query is answered using only the video
prefix available at its corresponding timestamp. Decoded frames
and SigLIP features are cached and reused across multiple queries
associated with the same video.

\begin{table*}[t]
\centering
\caption{\textbf{Comparison on StreamingBench and OVO-Bench (\%).}
StreamingBench results are reported on the RTVU subset, while
OVO-Bench results cover Backward Tracing, Real-Time Visual
Perception, and Forward Active Responding. Overall denotes the
macro-average across the three OVO-Bench categories.
Best and second-best listed scores are highlighted in
\textbf{bold} and \underline{underlined}, respectively.}
\label{tab:main_results}

\begingroup
\small
\setlength{\tabcolsep}{6pt}
\renewcommand{\arraystretch}{1.12}

\begin{NiceTabular*}{\textwidth}
  {@{\extracolsep{\fill}}lcccccc@{}}
\CodeBefore
  \rowcolor{JERAGroupGray}{3,9,22}
  \rowcolor{JERALightBlue}{25}
\Body

\toprule
\multirow{2}{*}{\textbf{Method}}
& \multirow{2}{*}{\textbf{\#Frame}}
& \multirow{2}{*}{\textbf{StreamingBench}$\uparrow$}
& \multicolumn{4}{c}{\textbf{OVO-Bench}$\uparrow$} \\
\cmidrule(lr){4-7}
& & & Backward & Real-Time & Forward & Overall \\

\midrule
\multicolumn{7}{c}{\textbf{Open-Source Offline Methods}} \\

LLaVA-Video-7B~\cite{zhang2024llava}
& 64 & -- & 40.40 & 63.52 & \underline{54.82} & 52.91 \\

LLaVA-OneVision-7B~\cite{li2024llava}
& 32 / 64 & 71.12 & 43.71 & 64.02 & 50.50 & 52.74 \\

MiniCPM-V 2.6-8B~\cite{yao2024minicpm}
& 32 & 67.44 & -- & -- & -- & -- \\

Qwen2-VL-72B~\cite{wang2024qwen2}
& 64 & -- & 56.95 & 61.92 & 49.30 & 56.06 \\

Qwen3-Omni-30B-A3B~\cite{xie2026streamov}
& 64 & -- & 55.10 & 68.80 & \textbf{56.90}
& \underline{60.27} \\

\midrule
\multicolumn{7}{c}{\textbf{Open-Source Online Methods}} \\

Dispider-7B~\cite{qian2025dispider}
& 1 fps & 67.63 & 36.06 & 54.55 & 34.72 & 41.78 \\

TimeChat-Online-7B~\cite{yao2025timechat}
& 1 fps & 75.28 & 44.50 & 61.40 & 36.80 & 47.57 \\

QueryStream-7B~\cite{zhang2026querystream}
& 1 fps & 75.32 & 42.10 & 61.40 & 39.03 & 47.51 \\

StreamForest-7B~\cite{zeng2026streamforest}
& 1 fps & 77.26 & 52.02 & 61.20 & 53.49 & 55.57 \\

HERMES-32B (6K)~\cite{zhang2026hermes}
& 1 fps & 80.20 & 57.71 & 71.93 & -- & -- \\

VST-7B~\cite{guan2026video}
& 2 fps & 79.50 & 56.70 & 67.20 & 54.00 & 59.30 \\

VST-32B~\cite{guan2026video}
& 2 fps & 80.70 & -- & -- & -- & -- \\

ThinkStream-3B~\cite{liu2026thinking}
& 2 fps & 75.00 & 52.30 & 67.03 & -- & -- \\

OASIS-8B~\cite{liang2026oasis}
& 0.5 fps & 78.22 & 57.21 & 78.14 & -- & -- \\

VideoChat3-4B~\cite{li2026videochat3}
& 4 fps & \underline{83.00} & -- & -- & -- & -- \\

Mage-VL-4B~\cite{yang2026mage}
& 1 fps & -- & 48.15 & 79.84 & -- & -- \\

StreamTTT-4B~\cite{chen2026streamttt}
& 2 fps & 81.32 & \underline{59.90} & 78.10 & -- & -- \\

\midrule
\multicolumn{7}{c}{\textbf{Evaluation in This Work}} \\

SimpleStream-9B (4f)~\cite{shen2026simple}
& 1 fps & 82.56 & 54.70 & \textbf{81.55} & 42.86 & 59.70 \\

SimpleStream-9B (8f)~\cite{shen2026simple}
& 1 fps & 82.08 & 55.69 & 77.89 & 46.69 & 60.09 \\

\textbf{JERA-9B (ours)}
& 1 fps & \textbf{83.72} & \textbf{66.26}
& \underline{80.62} & 48.41 & \textbf{65.10} \\

\bottomrule
\end{NiceTabular*}

\endgroup
\end{table*}

\subsection{Main Results}

Table~\ref{tab:main_results} summarizes the results on OVO-Bench and the Real-Time Visual Understanding (RTVU) subset of StreamingBench. We primarily compare JERA with our reproduced SimpleStream baselines using 4-frame and 8-frame windows under the same Qwen3.5-9B generation backbone. Results from other published methods are included for reference,
as their model configurations and evaluation protocols may
differ from ours in backbone choice or frame sampling.

\noindent\textbf{Results on OVO-Bench.} JERA achieves an overall accuracy of 65.10\%, outperforming the reproduced SimpleStream-4f and SimpleStream-8f baselines by 5.40 and 5.01 percentage points, respectively. The largest improvements occur on Backward Tracing (BT), where JERA reaches 66.26\%, exceeding the two baselines by 11.56 and 10.57 points. These gains suggest that query-adaptive access to historical evidence is particularly beneficial for questions requiring information beyond a fixed recent-frame window, especially when answering depends on recalling events no longer visible in the video frames immediately preceding the query.

Importantly, these gains are accompanied by competitive real-time perception performance. On Real-Time Visual Perception (RT), JERA achieves 80.62\%, outperforming SimpleStream-8f by 2.73 points while remaining 0.93 points below SimpleStream-4f. On Forward Active Responding (FAR), JERA reaches 48.41\%, improving upon the two baselines by 5.55 and 1.72 points. Overall, these results indicate that JERA strengthens historical reasoning while largely preserving real-time visual perception.

\noindent\textbf{Results on StreamingBench.}
JERA achieves 83.72\% accuracy on the RTVU subset, outperforming SimpleStream-4f and SimpleStream-8f by 1.16 and 1.64 percentage points, respectively. This further demonstrates the effectiveness of JERA across different streaming video understanding benchmarks, although RTVU accuracy does not directly measure inference latency or runtime efficiency.

\subsection{Ablation Studies}

\begin{table}[t]
    \centering
    \caption{\textbf{Component Ablation of JERA on OVO-Bench (\%).}
PER and CEA are evaluated on top of ERG.
BT and RT denote Backward Tracing and Real-Time Visual Perception,
respectively. Avg. is their arithmetic mean, rather than the
three-category OVO-Bench overall score.
$\surd$ and $\times$ indicate enabled and disabled components,
respectively.}
    \label{tab:component_ablation}
    \setlength{\tabcolsep}{6pt}
    \renewcommand{\arraystretch}{1.12}
    \begin{tabular}{ccc|ccc}
        \hline
        ERG & PER & CEA & BT$\uparrow$ & RT$\uparrow$ & Avg.$\uparrow$ \\
        \hline
        $\surd$ & $\times$ & $\times$ & 63.89 & 77.63 & 70.76 \\
        $\surd$ & $\times$ & $\surd$ & 64.04 & 78.54 & 71.29 \\
        $\surd$ & $\surd$ & $\times$ & 64.33 & 78.37 & 71.35 \\
        \hline
        $\surd$ & $\surd$ & $\surd$ &
        \textbf{66.26} & \textbf{80.62} & \textbf{73.44} \\
        \hline
    \end{tabular}
\end{table}

\noindent\textbf{Ablation of JERA Components} Table~\ref{tab:component_ablation} investigates the contributions of PER and CEA on top of ERG. With ERG alone, JERA achieves an average accuracy of 70.76\%, establishing a relevance-guided evidence routing baseline. Adding PER improves the average accuracy to 71.35\%, with consistent gains on both BT and RT. This indicates that relevance-based evidence selection alone does not necessarily provide sufficient information for answering a query. By progressively retrieving relevant historical events and retaining the most sufficient evidence combination, PER complements the initial routing with a mechanism that addresses incomplete evidence while limiting interference from unnecessary historical context. Alternatively, incorporating CEA raises the average accuracy to 71.29\%, with a more pronounced improvement on RT. This suggests that independently generating candidate answers and evaluating their evidence sufficiency and answer support provides an additional criterion for resolving competing predictions beyond initial relevance judgments. Notably, enabling both PER and CEA yields the best performance, achieving 66.26\% on BT and 80.62\% on RT, with an average accuracy of 73.44\%. The resulting gain of 2.68 percentage points over ERG alone exceeds the sum of their individual gains (1.12 points), suggesting a complementary effect between the two components. 
Specifically, PER addresses insufficient evidence through adaptive retrieval and combination selection, whereas CEA resolves ambiguity between predictions grounded in different temporal contexts. Together, these mechanisms extend relevance-guided routing beyond initial evidence selection by incorporating evidence sufficiency and candidate-specific answer support, leading to more reliable answers to streaming queries about current and historical video events.

\noindent\textbf{Ablation of ERG.} Table~\ref{tab:erg} examines the two design choices in ERG. With JEV fixed, SigLIP achieves the highest average accuracy of 73.44\%, outperforming DINOv2~\cite{oquab2023dinov2} and CLIP~\cite{radford2021learning} by 0.47 and 0.94 percentage points, respectively. Although DINOv2 performs marginally better on BT, SigLIP achieves stronger RT performance, suggesting a more balanced representation for organizing temporally evolving events. With DINOv2 fixed, replacing Decision3~\cite{d3_flash_2026} with JEV improves the average accuracy by 1.94 points, with a more pronounced gain on BT. This indicates that structured query-conditioned judgments provide more reliable relevance assessment, particularly when identifying historical evidence for backward reasoning. These results support the design choices adopted in ERG.

\begin{table}[t]
    \centering
    \small
    \setlength{\tabcolsep}{5pt}
    \renewcommand{\arraystretch}{1.1}
    \caption{\textbf{ERG Design Choices on OVO-Bench (\%).}
Event segmentation encoders are compared with JEV fixed, while relevance judgment models are compared with DINOv2 fixed. Avg. denotes the mean accuracy of BT and RT.}
    \label{tab:erg}
    \begin{tabular}{llccc}
        \hline
        Event Segmentation & Relevance
        & BT$\uparrow$ & RT$\uparrow$ & Avg.$\uparrow$ \\
        Encoder & Model & & & \\
        \hline
        DINOv2 & Decision3~\cite{d3_flash_2026}
        & 63.54 & 78.52 & 71.03 \\

        CLIP & JEV
        & 64.74 & \underline{80.25} & 72.50 \\

        DINOv2 & JEV
        & \textbf{66.37} & 79.57 & \underline{72.97} \\

        SigLIP (Ours) & JEV
        & \underline{66.26} & \textbf{80.62} & \textbf{73.44} \\
        \hline
    \end{tabular}
\end{table}

\begin{table}[h]
    \centering
    \scriptsize
    \setlength{\tabcolsep}{8pt}
    \renewcommand{\arraystretch}{1.15}
    \caption{\textbf{PER Design Choices on OVO-Bench (\%).}
$\surd$ and $\times$ denote enabled and disabled mechanisms.
Without sufficiency-guided stopping, PER retrieves up to six
historical events. If enabled in this setting, selection picks
the highest-sufficiency post-retrieval combination.
Without selection, PER uses the final accumulated combination.
Avg. is the arithmetic mean of BT and RT.}
    \label{tab:per}
    \begin{tabular}{ccccc}
        \hline
        \shortstack{Sufficiency-guided\\Stopping}
        & \shortstack{Optimal Combination\\Selection}
        & BT$\uparrow$
        & RT$\uparrow$
        & Avg.$\uparrow$ \\
        \hline
        $\times$ & $\times$ & 65.41 & 75.79 & 70.60 \\
        $\times$ & $\surd$  & 65.86 & 76.78 & 71.32 \\
        $\surd$  & $\times$ & 65.74 & 78.23 & 71.99 \\
        $\surd$  & $\surd$  & \textbf{66.26} & \textbf{80.62} & \textbf{73.44} \\
        \hline
    \end{tabular}
\end{table}

\noindent\textbf{Ablation of PER.} Table~\ref{tab:per} investigates the contributions of Sufficiency-guided Stopping and Optimal Combination Selection. Enabling Sufficiency-guided Stopping improves the average accuracy from 70.60\% to 71.99\%, with a more pronounced gain on RT, indicating that evidence sufficiency provides an effective criterion for controlling historical retrieval rather than indiscriminately accumulating additional context. 
Optimal Combination Selection improves the average accuracy from 70.60\% to 71.32\% when stopping is disabled and from 71.99\% to 73.44\% when stopping is enabled, yielding gains of 0.72 and 1.45 percentage points, respectively. By selecting
the evaluated combination with the highest sufficiency score, it can retain an earlier combination when subsequent additions lower the assessed sufficiency. Enabling both mechanisms
achieves the highest average accuracy of 73.44\%.

\begin{figure}[!t]
  \centering
  \includegraphics[width=\columnwidth]{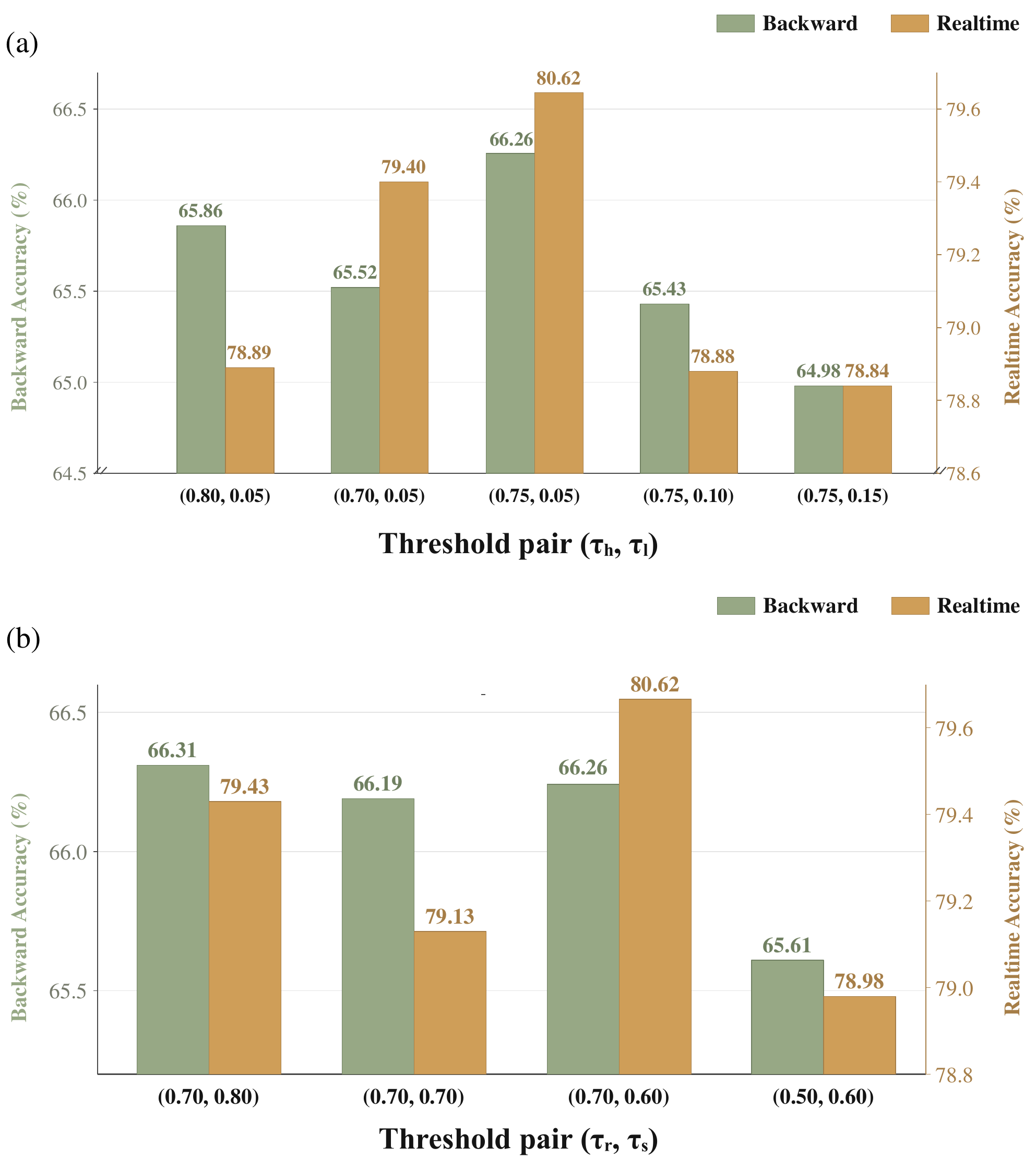}
  \caption{\textbf{Parameter Sensitivity Analysis of JERA on OVO-Bench.}
(a) Sensitivity to ERG's working-event relevance thresholds ($\tau_h$, $\tau_l$).
(b) Sensitivity to the historical-event relevance threshold ($\tau_r$) and evidence sufficiency threshold ($\tau_s$).
BT and RT accuracies correspond to the left and right y-axes,
respectively.}
  
  \label{fig:parameter_sensitivity}
\end{figure}

\begin{table}[b]
    \centering
    \small
    \setlength{\tabcolsep}{5pt}
    \renewcommand{\arraystretch}{1.15}
    \caption{\textbf{CEA Design Choices on OVO-Bench (\%).}
$\surd$/$\times$ denote enabled/disabled evidence sufficiency and
candidate-specific answer support. With both disabled, CEA resolves
disagreements by choosing the candidate from the event with higher
ERG relevance.}
    \label{tab:cea}
    \begin{tabular}{ccccc}
        \hline
        Sufficiency & Answer Support
        & BT$\uparrow$ & RT$\uparrow$ & Avg.$\uparrow$ \\
        \hline
        $\times$ & $\times$
        & 61.83 & 72.15 & 66.99 \\

        $\surd$ & $\times$
        & \underline{63.55} & 74.27 & 68.91 \\

        $\times$ & $\surd$
        & 62.61 & \underline{79.41} & \underline{71.01} \\

        $\surd$ & $\surd$
        & \textbf{66.26} & \textbf{80.62} & \textbf{73.44} \\
        \hline
    \end{tabular}
\end{table}

\noindent\textbf{Ablation of CEA.} Table~\ref{tab:cea} investigates the contributions of evidence sufficiency and answer support to candidate arbitration. When both signals are disabled, arbitration relies solely on ERG's initial relevance judgments. Incorporating evidence sufficiency improves the average accuracy from 66.99\% to 68.91\%, while answer support yields a larger improvement to 71.01\%, particularly on RT. This suggests that assessing candidate-specific evidence support provides an important criterion beyond initial relevance judgments. More importantly, combining both signals achieves the best average accuracy of 73.44\%, improving BT and RT by 4.43 and 8.47 percentage points over the relevance-only baseline, respectively. The complementary gains demonstrate that evaluating evidence completeness and candidate-specific answer support provides distinct yet complementary criteria for resolving competing predictions.

\begin{figure}[!t]
  \centering
  \includegraphics[width=\columnwidth]{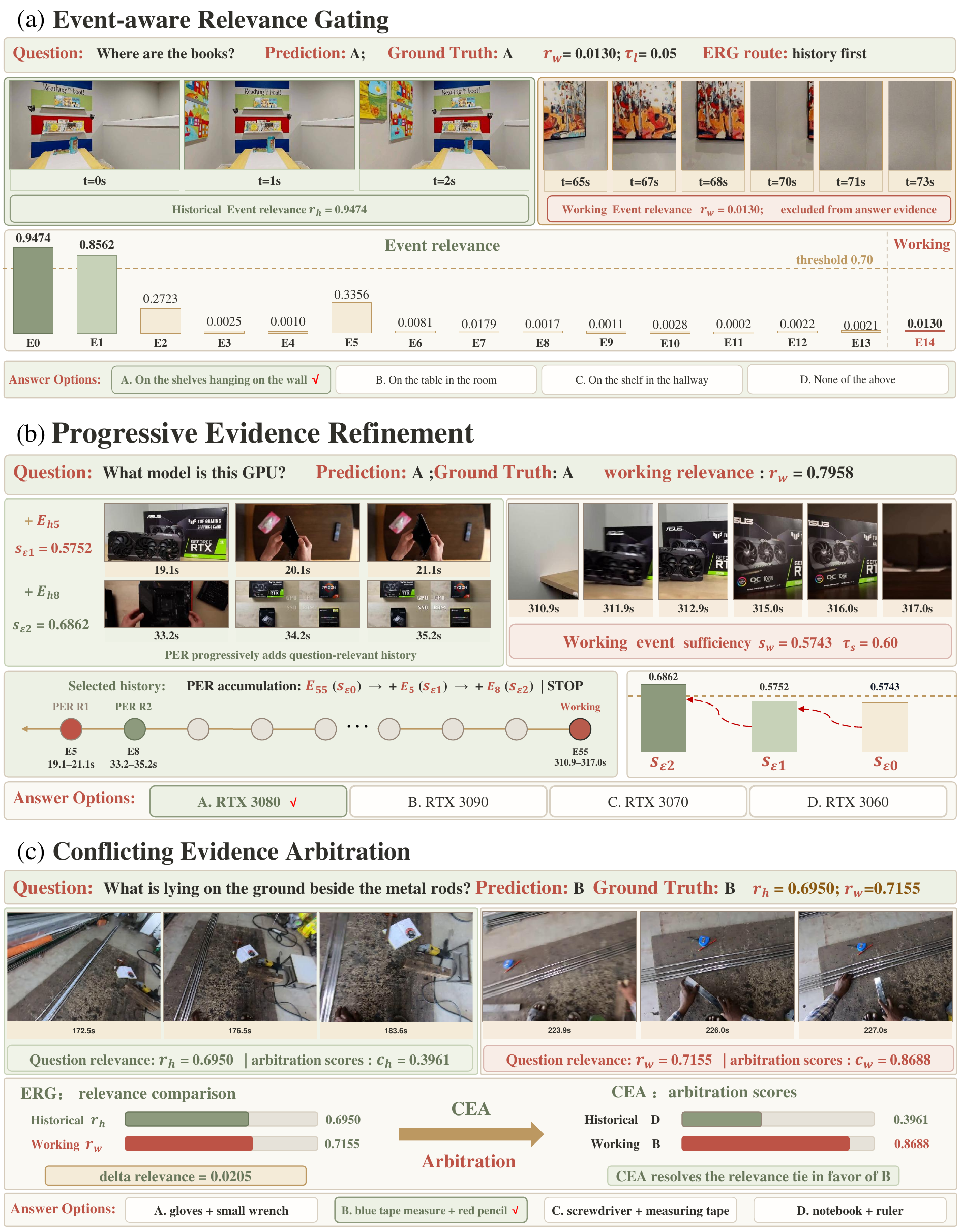}
  \caption{\textbf{Qualitative Results of JERA.}
(a) \textbf{ERG} routes the query ``Where are the books?'' to historical evidence.
(b) \textbf{PER} retrieves relevant history ($E_5$ and $E_8$) for ``What model is this GPU?'' until the evidence is sufficient.
(c) \textbf{CEA} resolves conflicting candidates for ``What is lying on the ground beside the metal rods?'' and selects the correct answer.
All three examples are correctly answered.}
  
  \label{fig:qualitative}
\end{figure}

\noindent\textbf{Parameter Sensitivity.} Fig.~\ref{fig:parameter_sensitivity} investigates the sensitivity of JERA to the thresholds governing evidence routing and refinement. For ERG, the configuration $(\tau_h,\tau_l)=(0.75,0.05)$ achieves the best performance on both BT and RT, reaching 66.26\% and 80.62\%, respectively. Deviating $\tau_h$ from 0.75 or increasing $\tau_l$ leads to lower accuracy, highlighting the importance of balancing working-event prioritization, historical evidence selection, and current--history arbitration. For PER, $(\tau_r,\tau_s)=(0.70,0.60)$ achieves the highest mean BT/RT accuracy among the tested settings. Increasing $\tau_s$ reduces RT accuracy, suggesting that overly stringent sufficiency requirements may lead to unnecessary evidence accumulation. Meanwhile, reducing $\tau_r$ to 0.50 decreases BT and RT accuracy by 0.65 and 1.64 percentage points, respectively, indicating that retrieving less relevant historical events can introduce distracting information. Overall, these results support the selected thresholds as a
balance between acquiring sufficient historical evidence
and avoiding unnecessary or distracting retrieval, thereby
promoting reliable answer generation across temporal contexts.

  

\subsection{Qualitative Analysis}

Fig.~\ref{fig:qualitative} presents three representative cases illustrating relevance-aware routing, sufficiency-guided refinement, and arbitration between conflicting answers.

\noindent\textbf{Relevance-Aware Evidence Routing.}
For ``Where are the books?'', the recent Working Event
(65--73s) is poorly aligned with the query
($r_w=0.0130<\tau_l=0.05$), whereas historical event
$E_0$ is highly relevant ($r_h=0.9474$).
ERG initializes PER with the most relevant historical event,
showing that query-conditioned relevance, not temporal
proximity, should guide evidence routing.

\noindent\textbf{Sufficiency-Guided Evidence Refinement.}
For ``What model is this GPU?'', the Working Event
(310.9--317.0s) is relevant ($r_w=0.7958$) but
insufficient ($s_0=0.5743<\tau_s=0.60$).
Adding $E_5$ (19.1--21.1s) barely changes sufficiency
($0.5752$), whereas $E_8$ (33.2--35.2s) raises it to
$0.6862$, supporting the correct RTX 3080 prediction.
The first retrieval leaves the evidence insufficient. After
adding $E_8$, the accumulated evidence reaches the sufficiency
threshold, and PER uses this combination to answer the query.

\noindent\textbf{Joint Arbitration of Conflicting Evidence.}
For ``What is lying on the ground beside the metal rods?'',
the historical and working events receive similar relevance scores
($r_h=0.6950$, $r_w=0.7155$; $\Delta r=0.0205$) and yield
conflicting answers (D: notebook and ruler; B: blue tape measure
and red pencil). CEA evaluates evidence sufficiency and
candidate-specific answer support for the two candidates.
The combined arbitration scores ($c_w=0.8688$ and $c_h=0.3961$)
favor B, the correct answer generated from the working event.
Together, ERG routes evidence, PER refines the evidence
combination, and CEA arbitrates competing answers.

\section{Conclusion}
We presented \textbf{JERA}, a training-free framework for judgment-guided streaming video understanding. ERG organizes the stream into events and routes queries to relevant current or historical evidence. PER retrieves history when evidence is insufficient and retains the highest-sufficiency combination. CEA resolves conflicts between current and historical predictions by jointly assessing evidence sufficiency and answer support. Using the same backbone, JERA improves OVO-Bench overall by 5.01 points and BT by 10.57 points over SimpleStream-8f, achieves 80.62\% on RT, and reaches 83.72\% on StreamingBench's RTVU subset, with the largest gains in historical reasoning.

\section*{LLM Usage Statement}

OpenAI's ChatGPT was used to assist with manuscript
drafting, structural organization, language refinement,
and the preparation of figure captions and method
descriptions. The research ideas, methodological design,
experiments, and reported results were independently
developed by the authors. All AI-assisted content was
reviewed and revised by the authors, who take full
responsibility for the accuracy, originality, and
scientific integrity of the manuscript.


{
    \small
    \bibliographystyle{ieeenat_fullname}
    \bibliography{main}
}

\clearpage

\end{document}